\documentclass[letterpaper]{article} 
\usepackage[preprint]{aaai2027}
\copyrighttext{Accepted at the AAAI 2027 Workshop on Artificial Intelligence for Time Series Analysis (AI4TS), non-archival.}
\usepackage[hyphens]{url}  
\usepackage{graphicx} 
\usepackage{natbib}  
\usepackage{caption} 
\usepackage{amsmath}
\usepackage{booktabs}

\title{Beyond the Update Boundary:\\
Explanation Reproducibility in Clinical Time-Series Models}
\author{
    Fatema Ferdous Tamanna\textsuperscript{\rm 1}\corresponding,
    K. M. Merajul Arefin\textsuperscript{\rm 2},
    Md Abdul Masud\textsuperscript{\rm 1}
}
\affiliations{
    \textsuperscript{\rm 1}Department of Computer Science and Information Technology, Patuakhali Science and Technology University, Bangladesh\\
    \textsuperscript{\rm 2}Department of Computer Science and Engineering, University of Dhaka, Bangladesh\\
    tamanna16@cse.pstu.ac.bd
}

\begin{document}

\maketitle

\begin{abstract}
Regulators ask developers to declare in advance how clinical models will be updated; after an update, explanations should change where the data changed, not with the random seed. For a two-stream ICU model (LSTM over hourly physiology, MLP over treatment context) updated over three eras of an audited MIMIC-IV cohort, with its physiological encoder frozen (a declared update boundary) or fine-tuned, we measure agreement of Integrated-Gradients attributions between seeds of the same update. Physiological seed agreement falls monotonically with the learning rate, from Spearman $\rho=0.95$--$0.97$ at the smallest of four rates to $0.68$--$0.74$ (frozen) and $0.42$--$0.53$ (fine-tuned) at the largest, also at a fixed training length, while final-era AUROC varies by at most 0.02. At the largest rate, one seed's top physiological channel lies outside another's top three for 5--27\% of patients. Agreement with the source model also falls; comparing it with seed agreement separates systematic drift from seed noise. Freezing raises physiological agreement mainly at larger rates but, under early stopping, lowers treatment-stream agreement; at each strategy's own five-seed-selected rate, full fine-tuning is at least as reproducible. Structure, not freezing, gives a guarantee: when the frozen stream enters the output as a separately rescaled score, its attribution ranking is preserved exactly, at a cost of at most 0.011 AUROC. We recommend reporting seed agreement for every stream alongside accuracy, declaring the learning rate and training length, and building invariance into the architecture where needed.
\end{abstract}

\begin{links}
    \link{Code}{https://github.com/empresst/update-boundary}
\end{links}

\section{Introduction}

Prediction models built on intensive-care time series degrade as practice, documentation and patient mix change over time \citep{davis2017calibration,nestor2019feature,finlayson2021clinician,guo2022evaluation}. Deployed models therefore need monitoring and periodic updating \citep{jenkins2021continual,feng2022clinical}. The U.S.\ FDA's Predetermined Change Control Plan (PCCP) guidance asks developers to state in advance which components an update will modify and how safety will be verified \citep{fda2024pccp}.

For multi-stream clinical models, an attractive declaration is a \emph{semantic} update boundary: keep the encoder of the physiological time series (vital signs, laboratory values) bit-for-bit fixed and retrain only the branch that encodes treatment context, which most directly reflects local practice. The implicit promise is that physiology is ``understood'' the same way before and after the update. A frozen encoder guarantees that the \emph{representation} of a patient's physiology is unchanged. It does not by itself keep the model's \emph{explanations} of physiology unchanged, because the fusion head that consumes the representation is still retrained; how much they change, and how much of that change is arbitrary, is an empirical question.

Explanations are expected to change after an update when the data have changed; the concern is change that does not come from the data. Users rely on having learned how a model behaves, and updates that break this can harm human--AI teams even when accuracy improves \citep{bansal2019updates}; the same concern has been raised for attributions as backward compatibility of explanations \citep{matsuno2024bcx}. Retraining with a different random seed can also change predictions and attributions at equal accuracy \citep{damour2022underspecification,black2022selective,watson2022agree}, making them partly arbitrary \citep{cooper2024arbitrariness}. The clinical value of post-hoc attributions is itself debated \citep{ghassemi2021false}, which makes it all the more important to know when they change for reasons unrelated to the data. We therefore treat stability not as a goal in itself but as a way to measure how much of the explanation change after an update depends on optimisation choices. Two seeds of the same update see the same data, so their disagreement is unambiguously arbitrary; learning rates are also compared on the same data, but a larger rate may absorb more genuine signal from it.

Prior work on an audited MIMIC-IV cohort showed that recording artifacts can reverse update comparisons \citep{tamanna2026audit,tamanna2026midi} and that a bounded update of this kind is non-inferior to full fine-tuning in discrimination at a shared learning rate, but not when each strategy is tuned separately \citep{tamanna2026audit}. Here we ask the complementary question: \emph{after such an update, how reproducible are the model's attributions over physiological time series across random seeds, and how does this depend on the learning rate and the update boundary?} We answer it with a factorial analysis of boundary and learning rate across all eras and both streams, a fixed-length control, calibration of agreement with the source model against seed-to-seed agreement, attributions resolved over time, and a neural score-fusion variant in which the frozen stream's attribution ranking is invariant by construction. That larger steps move a model further is expected, and with a nonlinear head it follows from the chain rule that a frozen encoder need not fix attributions. The chain rule gives the direction of the effect, not its size. Less obvious is how much of the resulting change is seed noise, that the accuracy used to approve an update barely registers it, whether freezing helps at conservative rates, that under early stopping it makes the retrained stream's attributions less reproducible, and what it costs to make the guarantee exact.

\paragraph{Contributions.}
(1) We show that explanation reproducibility after an update falls as the learning rate grows: across four learning rates spanning a 30-fold range, agreement between the attributions of two seeds of the same update decreases monotonically for both update strategies, both targets and both streams, also at a fixed training length, to $\rho=0.42$--$0.53$ for physiological attributions under full fine-tuning, while final-era AUROC changes by at most 0.02; a single-seed accuracy sweep can therefore select the least reproducible rate, as ours did, which selection on five seeds avoids.
(2) We show that freezing the encoder raises physiological seed agreement mainly at large learning rates but lowers treatment-stream agreement at all four main rates under early stopping, a penalty that largely disappears when both arms train equally long, and that at each strategy's own rate, selected on five seeds, the bounded update brings no reproducibility advantage.
(3) We calibrate agreement with the source model against seed agreement, separating systematic drift from irreproducibility, and show that the boundary's effect on agreement with the source depends on the learning rate.
(4) We show that a bit-identical encoder under a nonlinear head does not preserve the frozen stream's attribution ranking, whereas letting that stream enter the output as a separate, rescaled score, in a modular tree model or a neural score-fusion model, preserves it exactly ($\rho=1.000$), and we measure the cost for the neural model: at most 0.011 AUROC.
(5) Resolving attributions over the six-hour observation window, we show that within it drift is concentrated in which channels matter rather than in which hours.

\section{Related Work}

\paragraph{Temporal shift and updating of clinical models.}
Performance of clinical time-series models degrades over calendar time \citep{nestor2019feature,guo2022evaluation}, and parsimonious updates are often preferred to full revision \citep{steyerberg2004validation}. Successive unvetted updates can erode performance \citep{feng2021approval}. In machine learning, updates are restricted by penalising drift from initial weights \citep{li2018l2sp} or by tuning only selected layers \citep{kumar2022finetuning,lee2023surgical}. These works evaluate accuracy and forgetting; we study what a restricted update does to explanations.

\paragraph{Explanations across retraining and updates.}
Integrated Gradients \citep{sundararajan2017axiomatic} and TreeSHAP \citep{lundberg2020shap} assign per-feature importance. Explanations change under small input perturbations \citep{alvarezmelis2018robustness} and disagree across methods \citep{krishna2024disagreement}. Equally accurate models obtained by retraining with different seeds give different attributions, including on clinical images \citep{watson2022agree,black2022selective,ley2023consistent}, a consequence of underspecification \citep{damour2022underspecification}; along a hyperparameter grid, models of near-equal accuracy can rank different features highest \citep{bensmail2025hyper}. For model updates, backward compatibility of explanations measures agreement between old and new models on tabular data and enforces it with a training loss \citep{matsuno2024bcx}, extending prediction compatibility \citep{bansal2019updates}, and differencing the attributions of two model versions explains what an update changed \citep{hemmat2025delta}; we additionally calibrate such change against seed-to-seed agreement. In continual learning, the consistency of SHAP attributions across sequential updates has been measured for different learning strategies, with replay stabilising explanations in feed-forward but not recurrent networks \citep{cossu2023continualshap,cai2024shapc}; we study it under a declared parameter boundary and separate it from the learning rate and seed. Training dynamics matter too: the implicit regularisation of stochastic gradient descent can make attributions more robust to input perturbations \citep{mehrpanah2026robustness}; we measure a different quantity, agreement across updates and seeds. Explanation shift uses changes in a fixed model's SHAP values to detect data shift \citep{mougan2022explanation}, implicitly attributing all explanation change to the data; we separate it from optimisation-driven change.

\paragraph{Freezing and partial retraining.}
Gradient attributions depend strongly on a network's top layers \citep{adebayo2018sanity}, and retraining only the last layer on frozen features is used deliberately to move models off spurious features \citep{kirichenko2023dfr}, so a retrained head can change attributions over a frozen encoder. Comparing frozen-backbone transfer with full fine-tuning on chest X-rays, saliency changes in architecture-dependent ways \citep{elangovan2026finetuning}. To our knowledge, no prior work tests a declared freezing boundary in a multi-stream time-series model, compares it with the learning rate, or calibrates update-induced change against seed-to-seed agreement.

\section{Setup}

\paragraph{Data and eras.}
We use the audited MIMIC-IV~3.1 cohort of \citet{tamanna2026audit} \citep{johnson2023mimic}: ICU stays of at least 14 hours, with stays lacking ICU input/procedure records excluded and vasopressor ItemIDs harmonised across eras. Calendar year is estimated from the midpoint of MIMIC's anchor-year group plus the years elapsed since the anchor year; the source era is 2008--2013 and the adaptation eras are 2014--2016, 2017--2019 and 2020--2022. Within each adaptation era, subjects are split into a disjoint adaptation cohort and a held-out evaluation cohort. Inputs come from hours 0--5 of the stay, and labels mark vasopressor use and invasive ventilation (``intubation'') overlapping hours 8--14. Models are trained on all stays; evaluation and all attribution analyses use the \emph{incident} cohorts, i.e.\ stays without the intervention in hours 0--5. Final-era evaluation cohorts contain 2{,}124 (vasopressor) and 2{,}044 (intubation) stays.

The physiological time series themselves drift: a classifier two-sample test \citep{lopez2017c2st} on physiology-only features separates each adaptation era from the reference distribution with AUROC 0.70, 0.76 and 0.73 (lower 95\% bounds 0.685--0.747). A frozen encoder is therefore applied to inputs whose distribution has changed.

\paragraph{Model.}
The two-stream neural model has (i) a physiology encoder, a 2-layer LSTM (hidden size 64) over 51 hourly channels $\times$ 6 time steps; (ii) a treatment encoder, a 2-layer MLP over 49 stay-level treatment-context features (treatment and care-process variables plus age and sex); and (iii) a nonlinear fusion head (a 3-layer MLP with ReLU activations) mapping the concatenated embeddings to one logit per target; both targets are trained jointly in one model. Time-series models often fuse parallel sub-networks, such as recurrent and convolutional branches for classification \citep{karim2018lstmfcn} and forecasting \citep{tamanna2024iciset,tamanna2024sti}, but these branches read the same inputs; our two streams read different inputs, which is what allows an update to retrain one stream while leaving the other unchanged. As a contrast we use a modular tree model with separate XGBoost boosters on flattened physiology and on treatment features, combined by a logistic-regression fusion head.

\paragraph{Update arms.}
Starting from a source model trained on 2008--2013, the model is updated sequentially at the start of each adaptation era, using that era's adaptation data (from the second update onward, plus a replay sample of up to 500 earlier stays), with early stopping. \textbf{Bounded (B):} only the treatment encoder and the fusion head are retrained (17.8\% of neural parameters); the LSTM receives no gradient, $\nabla_{\theta_{\text{phys}}}\mathcal{L}=0$, and we verify that its weights are identical to the source model's after every update. For trees, a new treatment booster is fitted and the fusion head refitted; the physiology booster is untouched. \textbf{Full (C):} all neural parameters are retrained; for trees, new boosters are fitted on both streams and the head is refitted.

\paragraph{Learning-rate protocols.}
Both neural arms are run at four shared learning rates, $10^{-4}$, $3\times10^{-4}$, $10^{-3}$ and $3\times10^{-3}$, and, to check the top of this range, at $10^{-2}$, each with five seeds, which change only mini-batch order and dropout; the source model and all cohorts, including the replay sample, are shared. We analyse $3\times10^{-3}$ and $3\times10^{-4}$ in most detail, the rates B and C chose in an initial single-seed sweep at the first update ($3\times10^{-5}$ to $3\times10^{-3}$). The ``tuned'' protocol instead selects each arm's rate on all five seeds (highest selection-split AUROC on the incident cohorts, mean over both targets, after the third update): $3\times10^{-4}$ for B and $10^{-4}$ for C; no single seed would choose $3\times10^{-3}$ or $10^{-2}$ (Appendix). To separate the rate from training length, we also rerun the four main rates with a fixed budget of four epochs per update (the median kept under early stopping), a constant rate and no early stopping.

\paragraph{Attributions and stability.}
For the neural model we compute Integrated Gradients \citep{sundararajan2017axiomatic} of the target logit (50 steps; all-zero baseline, i.e.\ the training mean for standardised features and absence (or female, for sex) for the 8 binary treatment-context indicators; median completeness error 1.7--2.0\% of $|f(x)-f(x_0)|$ for the primary targets and 5.0\% for mortality). Physiological attributions are summed over the six time steps, giving a 51-dimensional physiology vector and a 49-dimensional treatment vector per patient. For trees we use TreeSHAP \citep{lundberg2020shap}. For patient $i$ in an era's evaluation cohort, let $\phi^{\text{upd}}_i$ and $\phi^{\text{src}}_i$ be the signed attribution vectors of the updated and source models within a stream. \emph{Attribution stability}, i.e.\ agreement with the source model, is
\begin{equation}
\bar\rho = \frac{1}{n}\sum_{i=1}^{n}\operatorname{Spearman}\!\left(\phi^{\text{upd}}_i,\ \phi^{\text{src}}_i\right),
\end{equation}
averaged over seeds; we also report top-5 Jaccard overlap. For the temporal analysis (Section~\ref{sec:time}) we keep the per-hour attributions and compute (a) the same Spearman stability over the full $51\times6$ channel--hour vector, and (b) each patient's per-hour share of absolute physiological attribution, compared between updated and source model by total-variation distance (0: identical temporal profile; 1: disjoint). \emph{Seed agreement} is the same quantity computed between two seeds of the same arm and rate (mean over the 10 seed pairs; final era in the main text, all three eras in the Appendix); it cannot reflect the data.

\section{Results}

\subsection{Explanation reproducibility falls with the learning rate}
\label{sec:repro}

\begin{figure}[t]
\centering
\includegraphics[width=\columnwidth]{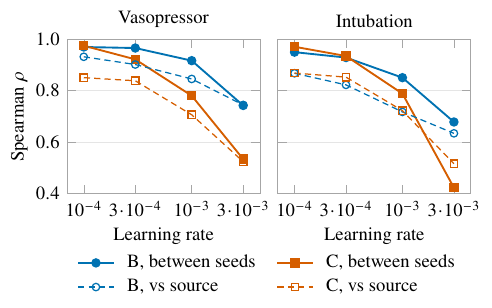}
\caption{Physiological attribution agreement of the neural model at four shared learning rates. Solid: between two seeds of the same update (final era); dashed: with the source model (era and seed mean). Values in Table~\ref{tab:fourlr}.}
\label{fig:lr}
\end{figure}

Seed agreement, measured after the third update (Figure~\ref{fig:lr}, solid; Table~\ref{tab:fourlr}), falls monotonically with the learning rate for both arms, both targets and both streams, also after the first and second updates and with gradient$\times$input in place of Integrated Gradients (Appendix, with intervals). For physiological attributions it drops from 0.95--0.97 at $10^{-4}$ to 0.68--0.74 for B and 0.42--0.53 for C at $3\times10^{-3}$: at that rate, the explanation a clinician sees depends substantially on the random seed of the update (mini-batch order and dropout). For 5.3\% (B) and 6.7\% (C) of vasopressor patients and 16.5\% and 27.0\% of intubation patients, the top physiological channel of one seed is not among the top three of another, compared with 0.1--1.9\% at $10^{-4}$. Accuracy barely registers this loss: across the four rates, final-era AUROC (5-seed means) is 0.772--0.777 (B) and 0.768--0.772 (C) for vasopressor and 0.807--0.818 and 0.803--0.823 for intubation, differences of at most 0.02 against seed-to-seed standard deviations of up to 0.012. At $10^{-2}$ the decline continues (physiological seed agreement 0.33--0.56; Table~\ref{tab:fourlr}) and accuracy starts to fall (final-era AUROC down to 0.763 for vasopressor and 0.782 for intubation). Training length does not explain the decline: with every rate trained for four epochs per update, seed agreement still falls monotonically for both arms, targets and streams (physiological 0.99--1.00 to 0.76--0.82 for B and 0.98 to 0.42--0.52 for C; Appendix), while AUROC varies by at most 0.017. Our initial single-seed sweep selected $3\times10^{-3}$ for B, the least reproducible of the four rates; with final-era accuracy differences this small, one seed is not enough to choose an update rate, whereas seed agreement drops by up to 0.55. Freezing raises physiological seed agreement mainly at the two larger rates; at the two smaller rates both arms reach at least 0.92. In the retrained treatment stream, B's seed agreement is lower than C's at all four rates (e.g.\ 0.58--0.74 vs 0.73--0.77 at $3\times10^{-3}$; about 0.5 for both at $10^{-2}$), a gap that depends on training length (Section~\ref{sec:treat}). At their own five-seed selected rates (B at $3\times10^{-4}$, C at $10^{-4}$), C is at least as reproducible in both streams (physiological 0.974 and 0.970 vs 0.965 and 0.928 for vasopressor and intubation; treatment 0.979 and 0.985 vs 0.907 and 0.921).

\subsection{Agreement with the source model}

\begin{table}[t]
\centering
\small
\begin{tabular}{llcccccc}
\toprule
 & & \multicolumn{3}{c}{lr $3\!\times\!10^{-3}$} & \multicolumn{3}{c}{lr $3\!\times\!10^{-4}$} \\
\cmidrule(lr){3-5}\cmidrule(lr){6-8}
Target & Era & B & C & sd & B & C & sd \\
\midrule
Vaso. & 2014--16 & .836 & .608 & .11 & .930 & .888 & .04 \\
      & 2017--19 & .759 & .527 & .08 & .887 & .820 & .05 \\
      & 2020--22 & .635 & .438 & .14 & .885 & .806 & .05 \\
\midrule
Intub. & 2014--16 & .685 & .543 & .07 & .851 & .899 & .07 \\
       & 2017--19 & .714 & .551 & .05 & .813 & .837 & .04 \\
       & 2020--22 & .503 & .455 & .14 & .802 & .820 & .10 \\
\midrule
\multicolumn{8}{l}{\emph{Seed agreement (final era)}} \\
Vaso.  & & .742 & .534 & & .965 & .921 & \\
Intub. & & .678 & .423 & & .928 & .934 & \\
\bottomrule
\end{tabular}
\caption{Physiological attribution stability of the neural model: mean per-patient Spearman $\rho$ between Integrated-Gradients attributions of the updated and the source model (5-seed means). B: bounded update (LSTM frozen); C: full fine-tuning; sd: standard deviation over the five seeds of the per-seed B$-$C difference. Seed agreement is the agreement between two seeds of the same arm and rate.}
\label{tab:main}
\end{table}

Agreement with the source model mixes adaptation with arbitrary change. It also decreases monotonically with the rate for both arms and both targets (Figure~\ref{fig:lr}, dashed); across the 30-fold range, era-averaged physiological agreement falls by 0.19 (B) and 0.33 (C) for vasopressor and by 0.23 (B) and 0.35 (C) for intubation. The boundary's effect depends on the rate: for vasopressor B$-$C is $+0.06$ to $+0.08$ at the two smaller rates and $+0.14$ to $+0.22$ at the two larger, whereas for intubation it lies between $-0.03$ and $0.00$ at the three smaller rates and becomes positive only above them ($+0.12$ at $3\times10^{-3}$, $+0.23$ at $10^{-2}$).

At $3\times10^{-4}$ (Table~\ref{tab:main}) the bounded update shows no advantage for intubation: B$-$C is $-0.05$, $-0.02$ and $-0.02$ across eras, within seed variation (SD of the per-seed difference 0.04--0.10; B higher in only 1--2 of 5 seeds), whereas for vasopressor B is higher in all 15 seed--era comparisons. With the single-seed choices (B at $3\times10^{-3}$, C at $3\times10^{-4}$), the full update agrees more with the source in the final era (vasopressor 0.635 vs 0.806; intubation 0.503 vs 0.820). Under the tuned protocol (B at $3\times10^{-4}$, C at $10^{-4}$) the answer depends on the target: B agrees more for vasopressor (0.885 vs 0.813) and less for intubation (0.802 vs 0.832; B$-$C $-0.08$ to $-0.03$ across eras). A comparison of boundaries that does not fix the rate thus depends on how the rates were chosen.

Calibrating against seed agreement separates systematic drift from irreproducibility. At $3\times10^{-3}$, B's final-era agreement with the source (0.64, 0.50) lies below its seed agreement (0.74, 0.68), so its drift exceeds run-to-run noise; for C, intubation agreement with the source (0.46) is about as high as seed agreement (0.42), so two seeds of the full update disagree with each other about as much as with the source. At $3\times10^{-4}$, seed agreement exceeds 0.92 for both arms and agreement with the source (0.80--0.89) is modest.

\subsection{Change moves to the treatment stream}
\label{sec:treat}

The bounded update concentrates retraining in the treatment branch, and attribution change follows (Table~\ref{tab:treat}). Treatment-stream stability is lower under B than under C in all 12 same-rate cells (2 targets $\times$ 3 eras $\times$ 2 rates), by 0.04--0.16 at $3\times10^{-3}$ and 0.06--0.11 at $3\times10^{-4}$, with B lower in at least 4 of 5 seeds in 10 of the 12 cells, and also at $10^{-3}$ and $10^{-4}$ (24 of 24 cells). Under the tuned protocol (B at $3\times10^{-4}$, C at $10^{-4}$), B is again lower in all six cells (by 0.06--0.15); with the single-seed choices the gap was 0.20--0.42. At $3\times10^{-4}$, where the physiological advantage is small, the bounded update is also less stable over all 100 inputs in all six cells. This relocation depends on training length. Under early stopping the bounded update trains longer (median epochs kept 12, 8, 4 and 4 vs 5, 3, 2 and 1 for C across the four rates); with both arms trained for four epochs, B's treatment-stream seed agreement equals or exceeds C's in 6 of 8 rate--target cells (not for intubation at the two larger rates), and its agreement with the source is lower in 5 of 8, by at most 0.05. Under early stopping, a boundary declared to protect one stream is thus paid for with larger change in the other; whether this is acceptable depends on which explanations clinicians rely on.

\begin{table}[t]
\centering
\small
\begin{tabular}{llcccccc}
\toprule
 & & \multicolumn{3}{c}{lr $3\!\times\!10^{-3}$} & \multicolumn{3}{c}{lr $3\!\times\!10^{-4}$} \\
\cmidrule(lr){3-5}\cmidrule(lr){6-8}
Target & Era & B & C & sd & B & C & sd \\
\midrule
Vaso. & 2014--16 & .601 & .638 & .07 & .782 & .884 & .07 \\
      & 2017--19 & .514 & .670 & .08 & .756 & .869 & .04 \\
      & 2020--22 & .418 & .547 & .11 & .722 & .837 & .06 \\
\midrule
Intub. & 2014--16 & .754 & .836 & .09 & .887 & .951 & .03 \\
       & 2017--19 & .662 & .791 & .05 & .844 & .903 & .02 \\
       & 2020--22 & .699 & .748 & .05 & .854 & .913 & .02 \\
\bottomrule
\end{tabular}
\caption{Treatment-stream attribution stability (Spearman $\rho$ against the source model; 5-seed means; sd as in Table~\ref{tab:main}). B is lower than C in every cell.}
\label{tab:treat}
\end{table}

\subsection{Where change comes from under a frozen encoder}

Under the bounded update the LSTM is bit-identical to the source model, yet physiological attribution stability is far from 1 (Table~\ref{tab:main}). At $3\times10^{-3}$ it falls across eras from 0.84 to 0.64 for vasopressor and reaches 0.50 for intubation in the final era. Because the encoder's output is unchanged, this change must come from the retrained components: Integrated Gradients propagates through the fusion head, and because the head is nonlinear, the gradient with respect to the physiology embedding depends both on the head's new weights and on the (also retrained) treatment embedding. Either can change which physiological channels drive each prediction; we do not separate the two contributions here. Freezing guarantees an invariant \emph{representation}, not an invariant \emph{explanation}.

\subsection{A structural guarantee: additive fusion}
\label{sec:additive}

In the modular tree model (shared booster learning rate $\eta=0.03$) the bounded update leaves the physiology booster untouched and the logistic head only rescales its output, so physiological attributions are rank-identical to the source model ($\rho=1.000$ in every era and seed). Under the full update they fall to 0.97, 0.89 and 0.78 (vasopressor) and 0.70, 0.68 and 0.68 (intubation) across eras. Treatment-stream stability is nearly equal between arms (differences $-0.024$ to $-0.001$); with separately tuned rates ($\eta=0.003$ for B, $0.1$ for C) it is instead higher under B in every cell, so for trees the treatment-stream comparison also depends on the learning rate. The refitted head can change the magnitude of the frozen stream's attributions but not their ranking: the guarantee comes from the stream entering the output additively, not from freezing alone.

The same guarantee can be built into the neural model. We replace the nonlinear fusion head with score-level fusion, $\text{logit}_k = e^{a_k}\,s^{\text{phys}}_k(x_{\text{phys}}) + s^{\text{treat}}_k(x_{\text{treat}})$, where each stream (the same LSTM and MLP encoders as above) ends in a small MLP giving one score per target and $a_k$ is a trainable per-target scale (details in the appendix). Under the bounded update the physiological encoder and its score head are frozen, so the physiological contribution can only be rescaled by $e^{a_k}>0$, and all its Integrated-Gradients attributions are multiplied by the same positive factor. In the final era, physiological attributions then agree exactly ($\rho=1.000$) with the source model and between seeds at every learning rate. With full fine-tuning, the same architecture loses seed agreement as before (0.98 at $10^{-4}$ to 0.65 and 0.53 at $3\times10^{-3}$ for vasopressor and intubation), so neither the frozen encoder nor the additive structure suffices alone. The guarantee is cheap: with each arm's rate chosen on five seeds by the same rule, the bounded score-fusion update is within 0.011 AUROC of the bounded two-stream update in every era and target (differences $-0.011$ to $+0.001$). The treatment stream is not protected: its seed agreement is again lower under the bounded update than under full fine-tuning at all four rates (e.g.\ 0.59--0.63 vs 0.69--0.73 at $3\times10^{-3}$; Table~\ref{tab:scorefusion}). Unlike a compatibility loss \citep{matsuno2024bcx}, which encourages agreement with the old model, this structure guarantees it for the frozen stream.

\subsection{Drift is across channels, not across hours}
\label{sec:time}

Summing attributions over the six hours could hide instability, so we repeat the analysis at $3\times10^{-3}$ and $3\times10^{-4}$ on the unsummed channel--hour attributions. Channel--hour stability tracks the summed measure (within 0.06 in every cell; slightly lower for intubation, slightly higher for vasopressor), and the boundary $\times$ learning-rate pattern is unchanged: in the final era at $3\times10^{-3}$, B vs C is 0.66 vs 0.46 (vasopressor) and 0.45 vs 0.39 (intubation). The temporal profile itself is largely preserved: the total-variation distance between source and updated per-hour attribution shares is 0.03--0.11 in all cells, smaller under B than C in 11 of 12 cells, and smaller at $3\times10^{-4}$ than at $3\times10^{-3}$ in all 12 arm--era--target comparisons (at $10^{-2}$, up to 0.17 for C). Because adding the time axis changes stability by at most 0.06 and the hour profile itself moves little, updates change \emph{which} physiological signals drive a prediction much more than \emph{when} in the observation window they are read. Updates also place slightly more attribution on the two most recent hours (+0.01--0.06 in all 24 arm--rate--era--target cells; at $10^{-2}$ the shift is absent for B on intubation and reverses for C); as sparse values are forward-filled, we report this descriptively. Full values are in the appendix.

\subsection{Context: discrimination}

Explanation stability must be weighed against accuracy. On the same cohort \citep{tamanna2026audit}, with a pre-specified non-inferiority margin of 0.015 AUROC (B non-inferior to C when the lower end of the 90\% bootstrap interval of the B$-$C difference exceeds $-0.015$), the neural bounded update was non-inferior or superior in 6 of 6 primary cells at $3\times10^{-3}$ (mean B$-$C $+0.007$), 5 of 6 at $3\times10^{-4}$ (mean $-0.001$), and 2 of 6 under that work's single-seed tuned protocol (mean $-0.009$). With rates selected on five seeds, final-era AUROC at the selected rates is 0.777 (B) vs 0.772 (C) for vasopressor and 0.818 vs 0.823 for intubation, and neither arm selects $3\times10^{-3}$ or $10^{-2}$, the rates with the largest bounded-update stability advantage. At the selected rates, bounding raises physiological agreement with the source for vasopressor only, does not raise seed agreement, and lowers treatment-stream agreement.

\section{Discussion}

\paragraph{Implications for change control.}
A PCCP-style declaration that ``the physiology encoder is frozen'' guarantees that the physiological representation is unchanged, but not that the model's physiological explanations are, nor that they are reproducible. Our results suggest three practical additions. \emph{(i) Report seed-to-seed attribution agreement when choosing update hyperparameters:} across the four main rates, final-era accuracy changed by at most 0.02 while seed agreement dropped by up to 0.55. Selection on five seeds avoided the least reproducible rates, where our single-seed sweep did not, and accuracy never shows how reproducible the chosen update is. \emph{(ii) Declare the optimisation budget, not only the parameter set:} on average the learning rate moved agreement with the source more than the boundary did, and it decided whether the boundary helped at all. Training length matters too: under early stopping B trains two to four times longer than C, and at an equal length B's final-era physiological agreement with the source exceeds C's in all eight rate--target cells, while its treatment-stream penalty largely disappears (Section~\ref{sec:treat}). \emph{(iii) Verify every stream:} report agreement for the retrained stream too, since bounding can relocate change. If invariance of one stream's attribution ranking is required, it can be designed into the architecture, as in the modular tree model or the neural score-fusion model, at little cost in accuracy.

\paragraph{Which change is desirable?}
Not all explanation change after an update is undesirable: when the data change, the reasons for a prediction may legitimately change too. A larger learning rate may absorb more of the new era's signal, so part of its additional explanation change could be legitimate adaptation; only seed disagreement marks change that is unambiguously arbitrary. These measurements cannot certify that the remaining change is clinically correct.

\paragraph{Why the head matters.}
For a fusion head $g$ acting on embeddings $(h_{\text{phys}}, h_{\text{treat}})$, the attribution of a physiological input depends on $\partial g/\partial h_{\text{phys}}$, which for a nonlinear $g$ depends on both the head's weights and $h_{\text{treat}}$; the bounded update is free to change both. A step size large enough to reshape $g$ or $h_{\text{treat}}$ can therefore reshape physiological attributions even though $h_{\text{phys}}$ is fixed; head training over frozen backbones is known to shape attributions \citep{gairola2025probe}. Consistent with this, the bounded update's fusion head moves further from the source as the rate grows (relative L2 change of its weights 0.18, 0.26, 0.46 and 1.05 after the third update, about twice that of the full update at the same rate), and its seed pairs whose heads differ more agree less in their physiological attributions (Spearman $-0.92$ and $-0.94$ for vasopressor and intubation across seed pairs and rates, and negative within every rate). Constraining the head with an L2-SP penalty \citep{li2018l2sp} is a softer alternative to the additive head of Section~\ref{sec:additive}, which removes the stream interaction altogether.

\paragraph{Limitations.}
All results come from one database, and the learning-rate, seed and training-length analyses use one neural model family (LSTM--MLP encoders with a nonlinear or a score-level fusion head); the tree model gives a structural contrast and a two-rate check of the learning-rate effect. External validation (e.g.\ eICU) is needed. We examined five learning rates; C's selected rate, $10^{-4}$, is the smallest of them, so a smaller rate might score higher still. The head mechanism above rests on correlation; we did not separate the head's contribution from the treatment branch's. Seeds vary only mini-batch order and dropout around a shared source model; other sources of training randomness, such as the source model or the data split, would probably lower seed agreement further. Both targets share one jointly trained model, and learning rates were selected on their mean AUROC. A rerun of the early-stopping protocol reproduced AUROC within 0.003 and seed agreement within 0.03 at the three smaller rates, and the sign of every final-era B--C difference above 0.01, but at $3\times10^{-3}$ B's seed agreement was 0.07 higher and its intubation agreement with the source 0.12 higher, so values at that rate are uncertain at this level. For the neural model we tested two gradient-based attribution methods; perturbation-based methods may behave differently. One treatment input, central-line presence, is affected by an unremapped ItemID change after 2017 (recorded prevalence 11\% to 7\%); it receives 0.4--2.8\% of treatment attribution, and excluding it changes treatment-stream stability by at most 0.005. The observation window is short (six hours) and sparse values are forward-filled, so per-hour attributions describe the model's weighting of time steps rather than the timing of measurements, and longer windows may show larger temporal drift. Stability does not imply that attributions are clinically correct. Adaptation and evaluation cohorts are ordered by calendar year only at the level of a subject's first stay, so the evaluation is retrospective rather than strictly prospective.

\section{Conclusion}

Freezing the time-series encoder of a clinical model is a declarable, verifiable update boundary, but the reproducibility of its explanations depends on optimisation choices. On audited MIMIC-IV data, seed-to-seed attribution agreement falls monotonically with the learning rate, also at a fixed training length, while final-era accuracy barely changes, so a single-seed accuracy sweep can select an irreproducible update; freezing improves physiological reproducibility mainly at large rates but, under early stopping, lowers it for the retrained stream, and at their own rates, selected on five seeds, full fine-tuning is at least as reproducible; within the six-hour window, the remaining drift lies in which physiological channels matter rather than when they are read. Letting the frozen stream enter the output as a separate score instead makes its attribution ranking invariant by construction, at a cost of at most 0.011 AUROC. Update declarations should therefore report seed-to-seed attribution agreement for every stream alongside accuracy, declare the learning rate and training length, and build invariance into the architecture where it is required.

\bibliography{ai4ts2027}

\appendix
\section{Additional Results}

\begin{table}[h]
\centering
\footnotesize
\setlength{\tabcolsep}{2.5pt}
\begin{tabular}{llccccccc}
\toprule
 & & \multicolumn{3}{c}{With source} & \multicolumn{2}{c}{Seeds, phys.} & \multicolumn{2}{c}{Seeds, treat.} \\
\cmidrule(lr){3-5}\cmidrule(lr){6-7}\cmidrule(lr){8-9}
Target & lr & B & C & B$-$C & B & C & B & C \\
\midrule
Vaso. & $10^{-4}$ & .931 & .850 & $+$.081 & .969 & .974 & .932 & .979 \\
 & $3{\cdot}10^{-4}$ & .901 & .838 & $+$.063 & .965 & .921 & .907 & .942 \\
 & $10^{-3}$ & .845 & .706 & $+$.138 & .916 & .780 & .814 & .853 \\
 & $3{\cdot}10^{-3}$ & .744 & .524 & $+$.219 & .742 & .534 & .579 & .726 \\
 & $10^{-2}$ & .564 & .309 & $+$.255 & .561 & .352 & .498 & .483 \\
\midrule
Intub. & $10^{-4}$ & .867 & .868 & $-$.001 & .949 & .970 & .951 & .985 \\
 & $3{\cdot}10^{-4}$ & .822 & .852 & $-$.030 & .928 & .934 & .921 & .957 \\
 & $10^{-3}$ & .717 & .722 & $-$.004 & .850 & .788 & .848 & .875 \\
 & $3{\cdot}10^{-3}$ & .634 & .516 & $+$.118 & .678 & .423 & .736 & .768 \\
 & $10^{-2}$ & .500 & .274 & $+$.226 & .424 & .329 & .559 & .557 \\
\bottomrule
\end{tabular}
\caption{Attribution agreement of the neural model at all five shared learning rates ($10^{-2}$ extends the main range): physiological agreement with the source model (5-seed means, averaged over the three eras) and final-era agreement between two seeds of the same update for the physiological and treatment streams. Every agreement column (all except B$-$C) decreases monotonically with the learning rate.}
\label{tab:fourlr}
\end{table}

\paragraph{Rate selection on five seeds.}
Selection-split AUROC after the third update (incident cohorts, mean over both targets; mean $\pm$ SD over five seeds) for B is 0.802$\pm$0.007, 0.803$\pm$0.007, 0.780$\pm$0.011, 0.776$\pm$0.016 and 0.757$\pm$0.024 at $10^{-4}$, $3\times10^{-4}$, $10^{-3}$, $3\times10^{-3}$ and $10^{-2}$, and for C 0.816$\pm$0.005, 0.807$\pm$0.004, 0.793$\pm$0.012, 0.761$\pm$0.032 and 0.736$\pm$0.026. Taken one seed at a time, B's best rate is $10^{-4}$ for two seeds and $3\times10^{-4}$ for three, and C's is $10^{-4}$ for all five. B's two smallest rates are within 0.001 of each other, and its seed agreement differs little between them (Table~\ref{tab:fourlr}).

\paragraph{Fixed training length.}
Under early stopping, the median epoch kept per update is 12, 8, 4 and 4 for B and 5, 3, 2 and 1 for C at $10^{-4}$, $3\times10^{-4}$, $10^{-3}$ and $3\times10^{-3}$. Retrained for four epochs per update at a constant rate (final weights), final-era physiological seed agreement is 0.997, 0.986, 0.931 and 0.823 (B) and 0.984, 0.943, 0.790 and 0.519 (C) for vasopressor, and 0.993, 0.975, 0.898 and 0.760 (B) and 0.985, 0.951, 0.789 and 0.416 (C) for intubation; treatment-stream seed agreement also falls monotonically in all four arm--target series. Final-era AUROC varies across the rates by at most 0.007 (B) and 0.017 (C).

\paragraph{Top-5 overlap.}
At $3\times10^{-3}$, the Jaccard overlap of the top-5 physiological features with the source model shows the same pattern as Spearman correlation: B vs C is 0.63 vs 0.46, 0.55 vs 0.43 and 0.49 vs 0.42 (vasopressor) and 0.44 vs 0.38, 0.48 vs 0.39 and 0.37 vs 0.35 (intubation) across eras; for treatment features, B is lower than C in every era (e.g.\ final era 0.31 vs 0.38 and 0.60 vs 0.63).

\paragraph{Temporal analysis.}
Table~\ref{tab:time} gives channel--hour stability ($\rho_{ct}$), and the total-variation distance of per-hour attribution shares (TV). Seed agreement (final era) for $\rho_{ct}$ / TV: at $3\times10^{-3}$, B 0.747/0.054 and C 0.534/0.075 (vasopressor), B 0.632/0.064 and C 0.316/0.125 (intubation); at $3\times10^{-4}$, B 0.969/0.016 and C 0.928/0.024 (vasopressor), B 0.920/0.025 and C 0.920/0.029 (intubation). Recomputing the summed 51-channel stability from these runs reproduces Table~\ref{tab:main} to within $10^{-7}$.

\begin{table}[h]
\centering
\small
\setlength{\tabcolsep}{3pt}
\begin{tabular}{llcccc}
\toprule
 & & \multicolumn{2}{c}{B} & \multicolumn{2}{c}{C} \\
\cmidrule(lr){3-4}\cmidrule(lr){5-6}
lr & Target, era & $\rho_{ct}$ & TV & $\rho_{ct}$ & TV \\
\midrule
$3\!\times\!10^{-3}$ & Vaso 14--16 & .852 & .042 & .620 & .076 \\
 & Vaso 17--19 & .776 & .052 & .536 & .081 \\
 & Vaso 20--22 & .658 & .068 & .458 & .083 \\
 & Intub 14--16 & .653 & .067 & .501 & .083 \\
 & Intub 17--19 & .673 & .058 & .499 & .091 \\
 & Intub 20--22 & .451 & .079 & .394 & .112 \\
\midrule
$3\!\times\!10^{-4}$ & Vaso 14--16 & .945 & .028 & .904 & .031 \\
 & Vaso 17--19 & .899 & .031 & .833 & .040 \\
 & Vaso 20--22 & .897 & .032 & .820 & .045 \\
 & Intub 14--16 & .840 & .044 & .895 & .041 \\
 & Intub 17--19 & .782 & .053 & .830 & .057 \\
 & Intub 20--22 & .779 & .057 & .818 & .066 \\
\bottomrule
\end{tabular}
\caption{Temporal attribution stability of the neural model (5-seed means).}
\label{tab:time}
\end{table}

\paragraph{Uncertainty, eras and a second attribution method.}
Across the 10 seed pairs, final-era physiological seed agreement at $10^{-4}$, $3\times10^{-4}$, $10^{-3}$ and $3\times10^{-3}$ ranges over 0.945--0.988, 0.947--0.983, 0.897--0.932 and 0.625--0.851 (B) and 0.962--0.981, 0.885--0.958, 0.718--0.828 and 0.392--0.647 (C) for vasopressor, and over 0.904--0.981, 0.885--0.964, 0.818--0.887 and 0.579--0.764 (B) and 0.958--0.979, 0.916--0.953, 0.704--0.831 and 0.230--0.573 (C) for intubation; for C the ranges of adjacent rates never overlap. Patient-bootstrap 95\% intervals are within $\pm0.005$ of every value, but the pairs share seeds, so the pair range is the better guide to seed-to-seed spread. Seed agreement falls monotonically with the rate after each of the three updates in all 24 arm--target--era--stream series, and at $3\times10^{-3}$ physiological seed agreement also falls with each sequential update for both arms and targets (e.g.\ C, vasopressor: 0.71, 0.57, 0.53). With gradient$\times$input in place of Integrated Gradients it is also monotonic in all 24 series (final-era physiological 0.94--0.97 at $10^{-4}$ to 0.66--0.71 for B and 0.37--0.48 for C at $3\times10^{-3}$), although per patient the two methods agree only moderately (Spearman 0.76--0.84).

\paragraph{Seed counts.}
Number of seeds (of 5) in which B's physiological stability exceeds C's, by era: at $3\times10^{-3}$, vasopressor 5, 5, 4 and intubation 5, 5, 3; at $3\times10^{-4}$, vasopressor 5, 5, 5 and intubation 1, 1, 2. Standard deviations of the per-seed B$-$C difference in the final era are 0.145 (vasopressor) and 0.139 (intubation) at $3\times10^{-3}$, and 0.050 and 0.099 at $3\times10^{-4}$.

\paragraph{Secondary target: in-hospital mortality.}
For in-hospital mortality (whole-stay outcome; shared rate $3\times10^{-4}$), final-era physiological stability is 0.964 (B) vs 0.893 (C) for the neural model and 1.000 vs 0.827 for trees, while treatment-stream stability is again lower under B for the neural model (0.920 vs 0.963), consistent with relocation of change.

\paragraph{Tree model, all eras.}
At $\eta=0.03$, TreeSHAP physiological stability under C: vasopressor 0.966, 0.890, 0.780; intubation 0.699, 0.684, 0.680 (B: 1.000 throughout). Treatment-stream stability, B vs C: vasopressor 0.781 vs 0.805, 0.520 vs 0.541, 0.462 vs 0.468; intubation 0.924 vs 0.932, 0.766 vs 0.767, 0.762 vs 0.765. Seed agreement (final era, mean over the 10 seed pairs; seeds change the boosters' row and column subsampling and the head's cross-fitting folds; the source model is shared) also falls with the booster learning rate in all six comparisons available: under C, physiological 0.93 vs 0.84 (vasopressor) and 0.87 vs 0.69 (intubation) and treatment 0.84 vs 0.65 and 0.97 vs 0.93 from $\eta=0.03$ to $0.1$; under B, treatment 0.97 vs 0.85 and 0.99 vs 0.97 from $\eta=0.003$ to $0.03$ (physiological 1.000 throughout).

\paragraph{Neural score-fusion model.}
Each stream's encoder (the 2-layer LSTM with layer normalisation; the 2-layer MLP) is followed by a 2-layer MLP (32 hidden units, ReLU, dropout) giving one score per target; the scales $a_k$ start at 0. The source model is trained like the two-stream source (five seeds; the seed with the median early-stopping AUROC is kept), and updates use the same eras, cohorts, replay sample, loss, optimiser and early stopping. Under B the physiological encoder and its score head are frozen, and we verify that they are bit-identical to the source after every update; under C all parameters are retrained. Every arm is run at the four rates with five seeds. Rates are selected by the same rule for both architectures: the rate with the highest selection-split AUROC (incident cohorts, mean over the two targets) after the third update, averaged over the five seeds. This selects $10^{-4}$ for both score-fusion arms, and $3\times10^{-4}$ (B) and $10^{-4}$ (C) for the two-stream model (score fusion was run at the four rates up to $3\times10^{-3}$; adding $10^{-2}$ does not change the two-stream choice). At these rates, final-era AUROC is 0.766 (B) and 0.774 (C) for vasopressor and 0.819 and 0.835 for intubation, against 0.777, 0.772, 0.818 and 0.823 for the two-stream model; across eras and targets, the score-fusion update differs from the two-stream update by $-0.011$ to $+0.001$ (B) and $-0.004$ to $+0.011$ (C). Before any update, the two source models differ by $-0.004$ to $+0.009$. Table~\ref{tab:scorefusion} gives attribution agreement at all four rates.

\begin{table}[h]
\centering
\footnotesize
\setlength{\tabcolsep}{3pt}
\begin{tabular}{llcccccc}
\toprule
 & & \multicolumn{2}{c}{Phys., C} & \multicolumn{2}{c}{Treat., source} & \multicolumn{2}{c}{Treat., seeds} \\
\cmidrule(lr){3-4}\cmidrule(lr){5-6}\cmidrule(lr){7-8}
Target & lr & source & seeds & B & C & B & C \\
\midrule
Vaso. & $10^{-4}$ & .854 & .976 & .802 & .892 & .947 & .976 \\
 & $3{\cdot}10^{-4}$ & .818 & .934 & .654 & .871 & .855 & .952 \\
 & $10^{-3}$ & .720 & .857 & .518 & .777 & .713 & .846 \\
 & $3{\cdot}10^{-3}$ & .540 & .646 & .390 & .576 & .588 & .687 \\
\midrule
Intub. & $10^{-4}$ & .873 & .975 & .886 & .942 & .962 & .983 \\
 & $3{\cdot}10^{-4}$ & .844 & .940 & .796 & .928 & .913 & .963 \\
 & $10^{-3}$ & .744 & .850 & .706 & .855 & .791 & .874 \\
 & $3{\cdot}10^{-3}$ & .525 & .530 & .553 & .697 & .634 & .730 \\
\bottomrule
\end{tabular}
\caption{Attribution agreement of the neural score-fusion model (final era; Spearman $\rho$; 5-seed means), with the source model and between two seeds of the same update. Under B, physiological agreement is 1.000 with the source and between seeds at every rate. Every column decreases monotonically with the learning rate, and B is below C in every treatment-stream cell.}
\label{tab:scorefusion}
\end{table}

\paragraph{Reproducibility.}
Code for the models, updates and attribution analyses is at \url{https://github.com/empresst/update-boundary}; the cohort audit it builds on is at \url{https://github.com/empresst/DataAudit}. MIMIC-IV is available to credentialed users through PhysioNet; no patient-level data are shared.

\end{document}